\documentclass[conference]{IEEEtran}
\usepackage{times}

\usepackage[numbers]{natbib}
\usepackage{multicol}
\usepackage[bookmarks=true]{hyperref}
\usepackage{graphicx}
\usepackage{amsmath,amssymb,bm}
\usepackage{booktabs}
\usepackage{multirow}
\usepackage{xcolor}
\hypersetup{pdftitle={PEACH: Grasping Fast, Accelerating Objects with a VLA and High-Speed Vision},pdfauthor={Taiga Ohbe, Taku Senoo, Atsushi Konno}}

\begin{document}

\title{PEACH: Grasping Fast, Accelerating Objects\\with a VLA and High-Speed Vision}

\author{\IEEEauthorblockN{Taiga Ohbe, Taku Senoo, and Atsushi Konno}
\IEEEauthorblockA{Hokkaido University, Sapporo, Japan}}

\maketitle

\begin{abstract}
Vision-language-action (VLA) models have recently been applied to moving objects, but they have mostly been evaluated at up to about 1\,m/s, and faster objects have mainly been struck or caught in flight, which tolerates larger errors than grasping.
Prior work reduces or compensates for inference latency; we hypothesize that perception remains the bottleneck: (H1) explicitly estimating the object's motion, which most VLAs and world action models (WAMs) lack, lets a policy match it despite latency, and (H2) high-rate observations fed directly to action generation keep this estimate fresh for fast, accelerating objects.
Here, we propose PEACH: Perception-Enhanced Agile Control of VLAs with High-Speed Vision. It augments a pretrained VLA with a lightweight fast module that reads high-speed vision at hundreds of fps and encodes the object's motion state into a motion feature, and with an asynchronous flow-matching action expert that updates action chunks at about 100\,Hz.
In preliminary simulation experiments on conveyor grasping at 0.1--1.8\,m/s and up to 2.5\,m/s$^2$, PEACH outperforms all eight VLA and WAM baselines in every condition and at every speed, reaching 86.9\% at constant speed versus 15.0\% for the strongest baseline.
Removing the motion feature reduces success to 11.7\% (H1), and under acceleration, success falls from 88--89\% at 250--500\,fps to 72--74\% at 50--100\,fps (H2).
We further plan to validate PEACH with a real robot arm and conveyor.
\end{abstract}

\IEEEpeerreviewmaketitle

\section{Introduction}
Robots pick objects from moving conveyors in warehouses and factories~\cite{islam2020conveyor} and sort recyclable waste on them~\cite{kiyokawa2021waste}, and crossbelt sorters already convey goods at up to 2.5\,m/s~\cite{interroll2020mx025h}.
Because these objects vary widely in shape and category, language-conditioned generalist policies such as vision-language-action (VLA) models are well suited.
Yet among dynamic tasks in which objects follow equations of motion, fast conveyor grasping is one of the most demanding: unlike striking, which needs alignment only at a brief contact, or catching, which tolerates larger errors, the gripper must stay aligned with the object in 3-D until its fingers close; at 1.8\,m/s, a 1\,cm error corresponds to 5.6\,ms.
Moreover, VLAs are trained and evaluated mainly on static tasks, and their performance degrades sharply once the target moves~\cite{fang2026domino,xie2026dynamicvla}.

Recent work has begun to extend VLAs to moving objects.
Some studies reduce or absorb inference latency with compact models or asynchronous execution~\cite{black2025rtc,shukor2025smolvla,xie2026dynamicvla}.
Other studies instead predict future robot states, object states, or observations~\cite{fang2026domino,lou2026dynamicwam,syed2026ahead,tang2025vlash}.
Still, grasping has mostly been evaluated at up to about 1\,m/s~\cite{syed2026ahead,xie2026dynamicvla}, PUMA, trained at up to 0.1\,m/s, reaches 18\% on ten simulated tasks at unseen maximum speeds of 0.5--1.5\,m/s~\cite{fang2026domino}, and faster objects are mainly struck or caught~\cite{syed2026ahead,tang2025vlash}.

We hypothesize that high-speed dynamic manipulation is limited by two perception bottlenecks (H1 and H2 in Sec.~\ref{sec:problem}).
First, most VLAs for moving objects do not explicitly estimate the object's motion state; without it, a policy cannot separate tasks with different motion conditions in its observation space or respond to each differently.
Second, the cameras are too slow: to our knowledge, these VLAs use standard cameras at tens of frames per second (fps), whose sparse, stale frames might miss the cues needed for fast, accelerating objects, however fast actions are generated.

\begin{figure}[t]
  \centering
  \includegraphics[width=\columnwidth]{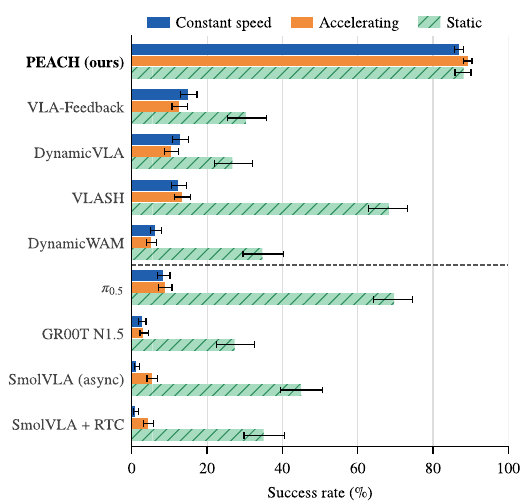}
  \caption{\textbf{In simulation, PEACH grasps seen moving objects in 87--89\% of trials; no baseline exceeds 15.0\%.}
  Conveyor grasping with a Franka Research~3 (FR3) and a Robotiq 2F-85. \emph{Constant speed}: belt at 0.1--1.8\,m/s at grasp (1{,}000 trials).
  \emph{Accelerating}: belt speeding up or slowing down at grasp, $|a| = 0.5$--$2.5$\,m/s$^2$ (1{,}000). \emph{Static}: 300 trials.
  Measured latencies are applied in simulation. Error bars: 95\% Wilson intervals (PEACH: three seeds pooled).
  Methods above the dashed line target moving objects; those below are generalist VLAs.}
  \label{fig:success_overall}
\end{figure}

To address these two bottlenecks, we propose PEACH: Perception-Enhanced Agile Control of VLAs with High-Speed Vision. It augments a pretrained VLA with three components: high-speed vision that captures images at hundreds of fps, an LSTM that encodes the object's motion state, such as position and velocity, from keypoints in the recent frames into a motion feature, and an asynchronous action expert that updates action chunks at about 100\,Hz.
In simulated conveyor grasping with a Franka Research~3 (FR3) under its real joint velocity and acceleration limits, PEACH grasps objects moving at up to 1.8\,m/s, near the 2\,m/s maximum end-effector speed in the arm's datasheet, and accelerating at up to 2.5\,m/s$^2$, outperforming all eight VLA and world action model (WAM) baselines at every belt speed (Figs.~\ref{fig:success_overall} and~\ref{fig:speed}).

Our contributions are as follows:
\begin{itemize}
  \item We study VLA grasping of moving and accelerating objects at up to 1.8\,m/s and 2.5\,m/s$^2$, under a real arm's joint limits in simulation, and report per-speed success.
  \item We propose PEACH, which decouples the slow vision-language model (VLM) from a fast pathway that supplies a motion feature, supervised with object position and velocity, at hundreds of hertz.
  \item In simulation, PEACH reaches 87--89\% success on seen moving objects versus at most 15.0\% for eight baselines; ablations suggest that moving objects need the motion feature and accelerating objects 250\,fps or more.
\end{itemize}

\section{Related Work}

\begin{figure*}[t]
  \centering
  \includegraphics[width=\textwidth]{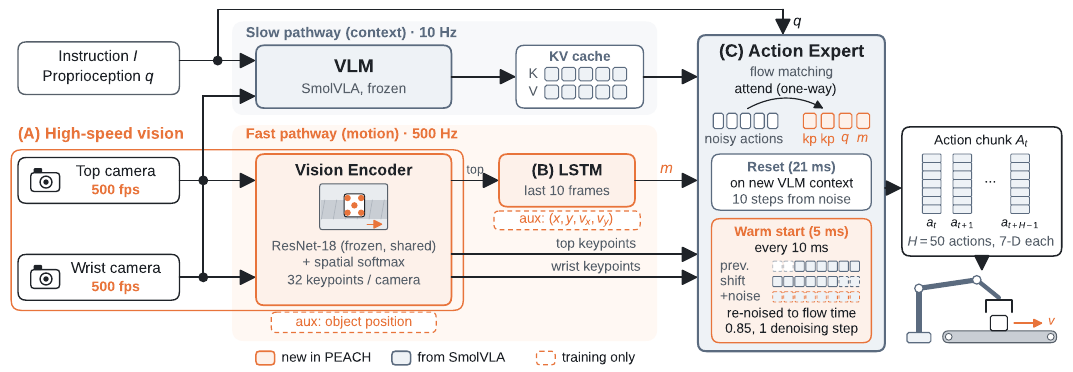}
  \caption{\textbf{PEACH architecture.} A frozen VLM provides task context at 10\,Hz,
  while a vision encoder extracts keypoints from 500\,fps images and an LSTM
  turns the top-camera keypoints into a motion feature $m$. The boxes labeled (A)--(C) correspond to Eq.~\eqref{eq:peach_error}. The action expert regenerates the action
  chunk every 10\,ms (warm start) and resets from noise whenever new VLM
  context arrives. The mean action age is 14\,ms.
  Dashed outputs are used only in training.}
  \label{fig:arch}
\end{figure*}

\subsection{Vision-Language-Action Models}
VLA models~\cite{nvidia2025gr00t,black2024pi0,pi2025pi05,kim2024openvla,shukor2025smolvla} achieve general, dexterous manipulation by generating actions from the internet-scale knowledge of pretrained VLMs.
Parallel decoding~\cite{kim2025openvlaoft} and asynchronous or real-time chunk execution~\cite{black2025rtc,shukor2025smolvla,tang2025vlash} reduce or absorb action latency.
Dual-system VLAs pair a low-rate VLM with a higher-rate action policy~\cite{nvidia2025gr00t,zhang2024hirt}.
Concurrent with this work, Leap-VLA~\cite{yang2026leapvla} feeds fresh image features to the fast action expert and conditions it on the age of the VLM context, but is evaluated on static tasks.
However, most VLAs are trained mainly on static tasks, act on a single frame or a short, low-rate history, and do not estimate object motion, so they struggle with fast or accelerating objects~\cite{fang2026domino,xie2026dynamicvla} (Sec.~\ref{sec:experiments}).

\subsection{VLAs for Dynamic Object Manipulation}
DynamicVLA~\cite{xie2026dynamicvla} attributes the failure of prior VLAs on moving objects to the gap between the observation that conditions the actions and the state at execution, and narrows this gap with a compact backbone, continuous inference, and latency-aware action streaming.
PUMA~\cite{fang2026domino} attributes the failure to scarce dynamic data and single-frame observations and combines past optical flow with world queries to forecast future object states implicitly.
AHEAD~\cite{syed2026ahead} estimates velocity and acceleration explicitly from optical flow, predicts future visual tokens with a latent world model, and feeds them to a frozen VLA in place of the current observation.
\mbox{VLA-Feedback}~\cite{ji2026vlafeedback} corrects actions at the final denoising step with fresh observations, DynamicWAM~\cite{lou2026dynamicwam} conditions a WAM on flow history and explicit kinematic descriptors, and \mbox{DSDyn-VLA}~\cite{li2026dsdyn} adds optical flow and 30\,Hz residual reinforcement learning.
ForeTime-VLA~\cite{ma2026foretime} and ReflexVLA~\cite{chen2026reflex} predict future latent features and grasp objects from real conveyors.
Concurrently, RAVEL~\cite{chen2026ravel} also feeds the action expert fresh image features and the age of the VLM context, and grasps moving objects on a real conveyor with 30\,fps cameras.
SWEEP-Bench~\cite{honda2026sweep} shows that belt-speed input improves three VLAs and one WAM at up to 0.4\,m/s, with simulation paused during inference.
However, these methods perceive motion at video rates, and their motion estimates are either implicit or computed in a slow perception--action loop.

\subsection{High-Speed Vision for Dynamic Manipulation}
High-speed vision shortens perception latency and allows high-rate closed-loop control: 1\,kHz visual feedback lets a multifingered hand catch a falling object~\cite{Namiki2003}, and 1{,}000\,fps vision lets a fast add-on actuator compensate for the position errors of an industrial robot~\cite{Huang2016}.
Ball-catching and table-tennis systems use visual updates at 50--125\,Hz with trajectory prediction or task-specific learned policies~\cite{Bauml2010,DAmbrosio2023,Mulling2013}, and robots with event cameras intercept objects at up to 13--15\,m/s~\cite{Forrai2023,Wang2022}.
Each of these systems is designed for a single task; PEACH brings high-speed perception into a language-conditioned generalist policy.

\section{Problem Statement and Hypotheses}
\label{sec:problem}
\subsection{Problem Statement}
Given a language instruction $I$, a generalist policy $\pi$, such as a VLA or a WAM, outputs an action chunk $\mathbf{A}_t$ that is executed from time $t$:
\begin{equation}
  \mathbf{A}_t = \left\{\mathbf{a}_{t+\tau}\right\}_{\tau \in [0,\, HT)}
  = \pi\left(\mathbf{O}_{t-\Delta t}, I\right),
  \label{eq:vla}
\end{equation}
where $\mathbf{O}_{t-\Delta t}$ is the observation captured at time $t-\Delta t$, $H$ is the chunk length, $T$ is the control period, and $\tau$ is the time elapsed since the execution of $\mathbf{A}_t$ began.
The latency $\Delta t$ from observation capture to action output is
\begin{equation}
  \Delta t = t_i + t_a + t_c,
  \label{eq:delay}
\end{equation}
where $t_i$ is the inference time of the backbone (a VLM for VLAs, or a video or world model for WAMs), $t_a$ is the time to generate actions (e.g., the action expert's denoising steps), and $t_c$ is the camera capture and transfer latency.
The action $\mathbf{a}_{t+\tau}$ thus uses an observation of \emph{age} $\Delta t + \tau$.
This age is harmless for a stationary object, but a moving object travels
\begin{equation}
  e(\tau) = v\left(\Delta t + \tau\right) + \tfrac{1}{2}\,a\left(\Delta t + \tau\right)^{2}
  \label{eq:displacement}
\end{equation}
during this interval, with the object's velocity $v$ at observation and constant acceleration $a$.
We include $a$ because conveyors change speed, falling objects accelerate, and objects handled by people move unpredictably; a grasp often cannot wait for steady motion.
Because the policy re-observes the object at every inference, errors from earlier chunks are largely corrected; we therefore consider the displacement along the belt during the last chunk, until the gripper has closed.

Moreover, a single observation $\mathbf{O}_{t-\Delta t}$ does not reveal the object's velocity or acceleration, and most existing VLAs and WAMs do not explicitly estimate them.
If the policy aims at the last estimated position, the grasp error, i.e., the object's position minus the aimed position, is given by
\begin{equation}
  \varepsilon_0 = \delta p + v\left(\Delta t + \tau\right) + \tfrac{1}{2}\,a\left(\Delta t + \tau\right)^{2},
  \label{eq:error_naive}
\end{equation}
where $\delta p = p - \hat{p}$ is the position estimation error.
We hypothesize that this error, which grows with $\Delta t$, $v$, and $a$, drives the failure of existing VLAs and WAMs on moving objects.
As $v$ and $a$ are set by the task, a policy can reduce it only by anticipating the displacement or reducing latency.

\subsection{Hypotheses}
If the policy instead extrapolates with estimated velocity $\hat{v}$ and acceleration $\hat{a}$, the error becomes
\begin{equation}
  \varepsilon = \delta p + \delta v\left(\Delta t + \tau\right) + \tfrac{1}{2}\,\delta a\left(\Delta t + \tau\right)^{2},
  \label{eq:residual}
\end{equation}
where $\delta v = v - \hat{v}$ and $\delta a = a - \hat{a}$ are the estimation errors; $\delta a = a$ if acceleration is not estimated.
Comparing Eqs.~\eqref{eq:error_naive} and~\eqref{eq:residual} suggests two hypotheses:
\begin{itemize}
  \item \textbf{H1 (Explicit motion estimation).}
  Explicitly estimating the object's motion state lets the policy match the object's velocity through grasp closure and replaces the $v(\Delta t + \tau)$ term with the much smaller $\delta v(\Delta t + \tau)$, so that success declines little as the displacement $e$ grows.
  \item \textbf{H2 (Fresh, high-rate perception).}
  Feeding high-rate observations directly to action generation, bypassing the VLM ($t_i$), shortens the latency, keeps the motion estimate fresh, and reduces the remaining terms in Eq.~\eqref{eq:residual}; its benefit grows with object speed and especially acceleration.
\end{itemize}

We test H1 by removing the motion feature and H2 by lowering the input frame rate and the action-expert rate (Sec.~\ref{sec:experiments}).

\section{PEACH}
\label{sec:method}
PEACH builds on SmolVLA~\cite{shukor2025smolvla} and adds three key components (Fig.~\ref{fig:arch}).
We chose SmolVLA for its compact, low-latency VLM; the new components could be added to other VLAs with a flow-matching action expert, such as $\pi_0$ and $\pi_{0.5}$~\cite{black2024pi0,pi2025pi05}.
The frozen VLM encodes the instruction, two camera images, and proprioception into a key--value (KV) cache at 10\,Hz.
In parallel, (A) high-speed vision captures images at hundreds of fps for a vision encoder that extracts object keypoints, (B) an LSTM encodes the recent keypoint history into a motion feature $m$, and (C) an asynchronous action expert regenerates the action chunk from these inputs without waiting for the VLM; we call (A) and (B) the fast pathway.
Each targets a term of the residual error:
\begin{equation}
  \begin{split}
  \varepsilon_{\mathrm{PEACH}} =
  \underbrace{\delta p}_{\text{(A)}}
  &+ \underbrace{\delta v}_{\text{(B)}}
  \bigl(\underbrace{t_c}_{\text{(A)}} + \underbrace{t_a + \tau}_{\text{(C)}}\bigr)\\
  &+ \tfrac{1}{2}\,\delta a\bigl(\underbrace{t_c}_{\text{(A)}} + \underbrace{t_a + \tau}_{\text{(C)}}\bigr)^{2},
  \end{split}
  \label{eq:peach_error}
\end{equation}
where (A) and (C) shorten the latency in both terms and (C) bypasses the VLM ($t_i$), whose context stays delayed.

\subsection{High-Speed Vision}
A top camera and a wrist camera ($512{\times}512$\,px) run at 500\,fps.
The vision encoder processes every frame (a 2\,ms sampling period), and every 50th frame goes to the VLM (10\,Hz).
The encoder is a ResNet-18~\cite{he2016resnet}, frozen and shared between the cameras, followed by a camera-specific head: a $1{\times}1$ convolution to 32 channels and a spatial softmax~\cite{levine2016e2e} that outputs 32 keypoints $(x, y)$.
Each camera's keypoints enter the action expert as one token.

\subsection{Motion Estimation}
An LSTM~\cite{hochreiter1997lstm} with 64 hidden units and layer normalization reads the top-camera keypoints of the last 10 frames (18\,ms) and their frame-to-frame differences.
Its output, the motion feature $m$, enters the action expert as a token.
A linear projection from $m$ to the object's position and velocity $(x, y, v_x, v_y)$ is trained with an auxiliary loss and discarded at inference.
PEACH does not extrapolate explicitly; the action expert learns from demonstrations to use position, velocity, and, implicitly, acceleration from the keypoints and $m$.
We do not estimate acceleration explicitly, as a second derivative is noisy and the $\delta a$ term is below 0.3\,mm at 2.5\,m/s$^2$ and 14\,ms; acceleration might instead act through a stale velocity estimate.

\subsection{Asynchronous Action Expert}
The action expert of SmolVLA generates a chunk of $H = 50$ actions (100\,ms at 500\,Hz) by flow matching~\cite{lipman2023flow}.
Each action is a 7-D command: end-effector linear and angular velocities and the gripper.
We append four tokens after the action tokens: the two keypoint tokens, proprioception, and $m$.
We retain the pretrained SmolVLA weights and zero-initialize the new input projections; action tokens attend to the new tokens but not vice versa.
Two generation modes run without waiting for each other.
A \emph{reset} (21\,ms) integrates 10 steps from noise whenever a new KV cache arrives.
Between resets, a \emph{warm start} (5\,ms) every 10\,ms shifts the previous chunk by the elapsed steps, pads its end with the last action, re-noises it to flow time 0.85, and integrates one step.
Expired actions are skipped, as in DynamicVLA~\cite{xie2026dynamicvla}.

\subsection{Training}
We train the action expert, the encoder heads, the new token projections, and the LSTM by imitation; the VLM and the ResNet-18 backbone stay frozen.
The loss is the flow-matching loss plus auxiliary losses: object position from the top-camera keypoints, 3-D object position from the wrist-camera keypoints when visible, and position and velocity from $m$.
The heads and the LSTM are first pretrained on the auxiliary losses alone for 1{,}000 steps each.
To match asynchronous execution, we delay VLM images by 0--50 frames, draw half the samples from shifted, re-noised ground-truth chunks to mimic the warm start, and drop the fast-pathway tokens in 10\% of samples.

\section{Preliminary Experiments}
\label{sec:experiments}

\textbf{Task and data.}
In MuJoCo~\cite{todorov2012mujoco} with robosuite~\cite{zhu2020robosuite} (2\,ms steps), an FR3 model from MuJoCo Menagerie~\cite{zakka2022menagerie} with a Robotiq 2F-85 gripper grasps one object from a conveyor and lifts it by 12\,cm.
We enforce the joint velocity and acceleration limits of the real robot, and each gripper finger closes at 150\,mm/s, the maximum finger speed in the real gripper's manual.
The belt speed at grasp ranges from 0.1 to 1.8\,m/s; in the accelerating condition, the belt is accelerating or decelerating at grasp with $|a| \in [0.5, 2.5]$\,m/s$^2$.
Objects are 109 meshes from Google Scanned Objects~\cite{downs2022gso}, YCB~\cite{calli2015ycb}, and RoboCasa~\cite{nasiriany2024robocasa}.
An expert with privileged state generated 28{,}800 moving and 3{,}240 static demonstrations with DART noise~\cite{laskey2017dart} (success rates in Table~\ref{tab:main}).
PEACH was trained for 400k steps (batch 32) in 87\,h on one RTX~5080.

\textbf{Baselines and evaluation.}
We compare against eight baselines (Table~\ref{tab:main}), each trained with its official recipe on the same demonstrations (resampled to its control rate) and run with its official inference scheme.
Each moving condition has 10 speeds $\times$ 100 trials, plus 300 static trials, with the same scenes for all methods and one training seed per model unless noted.
Each method's latency (one RTX~5080, batch 1, median of 50 calls; official inference code) is injected as simulation steps, so the object keeps moving during inference.
Replaying the expert's chunks through each baseline's inference schedule yields 81--95\% at constant speed for DynamicVLA, VLA-Feedback, VLASH, GR00T~N1.5, and SmolVLA + RTC but only 14.5--59.5\% for $\pi_{0.5}$ (synchronous), SmolVLA (async), and DynamicWAM, so the low success of these three partly reflects their schedules.

\begin{table}[t]
  \centering
  \caption{Success rate (\%) on seen objects. Lat.: median time per policy call on an RTX~5080 (VLA-Feedback: planner / final-step correction). Age: mean delay from the newest image used to executing the action ($\Delta t + \tau$), without camera delays. Both in ms. Samp.: training samples (M). RTC: real-time chunking.}
  \label{tab:main}
  \setlength{\tabcolsep}{3pt}
  \begin{tabular*}{\columnwidth}{@{}l@{\extracolsep{\fill}}rrrrrr@{}}
    \toprule
    Method & Lat. & Age & Samp. & Const. & Accel. & Static \\
    \midrule
    SmolVLA (async)~\cite{shukor2025smolvla} & 91 & 534 & 12.8 & 1.2 & 5.3 & 45.0 \\
    SmolVLA + RTC~\cite{black2025rtc} & 133 & 624 & 12.8 & 0.9 & 4.3 & 35.0 \\
    $\pi_{0.5}$~\cite{pi2025pi05} & 94 & 220 & 1.0 & 8.3 & 8.8 & 69.7 \\
    GR00T N1.5~\cite{nvidia2025gr00t,nvidia2025gr00tn15} & 46 & 421 & 0.3 & 2.6 & 3.1 & 27.3 \\
    DynamicVLA~\cite{xie2026dynamicvla} & 90 & 137 & 13.0 & 12.8 & 10.4 & 26.7 \\
    VLASH~\cite{tang2025vlash} & 52 & 224 & 1.0 & 12.4 & 13.3 & 68.3 \\
    VLA-Feedback~\cite{ji2026vlafeedback} & 45/4 & 30 & 1.9 & 15.0 & 12.6 & 30.3 \\
    DynamicWAM~\cite{lou2026dynamicwam} & 199 & 501 & 4.0 & 6.3 & 5.1 & 34.7 \\
    \midrule
    PEACH (50k steps) & 5$^\ast$ & 14 & 1.6 & 46.7 & 49.3 & 62.0 \\
    PEACH$^\dagger$ & 5$^\ast$ & 14 & 12.8 & \textbf{86.9} & \textbf{89.3} & \textbf{88.1} \\
    \midrule
    Expert (privileged) & -- & -- & -- & 98.6 & 99.2 & 98.7 \\
    \bottomrule
  \end{tabular*}\\[2pt]
  \parbox{\columnwidth}{\footnotesize $^\ast$Warm start; VLM (17\,ms) and resets (21\,ms) run asynchronously. $^\dagger$Mean of three seeds. DynamicVLA: reported 226\,ms on an RTX~A6000~\cite{xie2026dynamicvla}.}
\end{table}

\begin{figure}[t]
  \centering
  \includegraphics[width=\columnwidth]{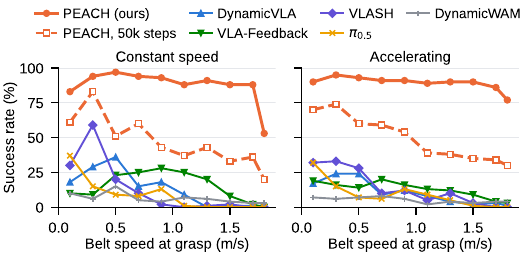}
  \caption{\textbf{PEACH stays above every baseline at every belt speed,} even at 50k training steps (dashed). Seen objects; 100 trials per point (PEACH: three seeds, 300). Not shown (below 20\%): GR00T N1.5, both SmolVLA variants.}
  \label{fig:speed}
\end{figure}

\textbf{Main results.}
PEACH succeeds in 86.9\% and 89.3\% of constant-speed and accelerating trials (mean of three seeds), whereas the strongest baselines reach 15.0\% (VLA-Feedback) and 13.3\% (VLASH), and SmolVLA trained like PEACH reaches 14.0\% and 12.7\% (Fig.~\ref{fig:success_overall}, Tables~\ref{tab:main} and~\ref{tab:ablation}).
The advantage persists with less training: PEACH at 50k steps (1.6M samples) stays above all baselines at every speed (Fig.~\ref{fig:speed}).
Success is lowest at the top speed of 1.8\,m/s (53\% at constant speed; expert, 89\%).

\begin{table}[t]
  \centering
  \caption{Ablations and generalization (success rate, \%; trials as in Table~\ref{tab:main}). ``$N$\,fps input'' feeds the encoder and the LSTM at $N$\,fps (LSTM window in parentheses); ``SmolVLA (same training)'' drops PEACH's fast pathway, proprioceptive token, delay augmentation, and warm starts (chunks every 68\,ms). $^\dagger$Mean of three seeds; others: one seed.}
  \label{tab:ablation}
  \setlength{\tabcolsep}{6pt}
  \begin{tabular*}{\columnwidth}{@{}l@{\hspace{10pt}}l@{\extracolsep{\fill}}r@{\extracolsep{0pt}\hspace{14pt}}r@{\hspace{14pt}}r@{}}
    \toprule
    Objects & Variant & Const. & Accel. & Static \\
    \midrule
    \multirow{13}{*}{Seen (109)} & PEACH (500\,fps, 18\,ms)$^\dagger$ & 86.9 & 89.3 & 88.1 \\
     & 500\,fps, 36\,ms window & 87.4 & 90.2 & 91.7 \\
     & 500\,fps, 180\,ms window & 84.0 & 83.1 & 88.0 \\
    \addlinespace[2pt]
     & 250\,fps input (36\,ms)$^\dagger$ & 88.1 & 88.3 & 89.4 \\
     & 100\,fps input (90\,ms)$^\dagger$ & 74.2 & 72.0 & 88.7 \\
     & 50\,fps input (180\,ms)$^\dagger$ & 75.5 & 73.9 & 88.6 \\
     & 25\,fps input (360\,ms)$^\dagger$ & 57.6 & 59.0 & 87.9 \\
    \addlinespace[2pt]
     & Action expert at 50\,Hz & 82.3 & 81.8 & 86.3 \\
     & Action expert at 25\,Hz & 78.6 & 65.6 & 75.3 \\
    \addlinespace[2pt]
     & $-$LSTM (motion feature) & 11.7 & 15.6 & 84.3 \\
     & LSTM w/o auxiliary loss & 21.5 & 27.9 & 86.0 \\
     & LSTM $\to$ optical flow & 48.0 & 49.6 & 84.0 \\
     & SmolVLA (same training) & 14.0 & 12.7 & 70.0 \\
    \midrule
    \multirow{13}{*}{Unseen (22)} & PEACH (500\,fps, 18\,ms)$^\dagger$ & 55.8 & 59.0 & 66.2 \\
     & 500\,fps, 36\,ms window & 53.9 & 57.7 & 70.7 \\
     & 500\,fps, 180\,ms window & 49.0 & 52.6 & 71.7 \\
    \addlinespace[2pt]
     & 250\,fps input (36\,ms)$^\dagger$ & 58.2 & 61.7 & 67.3 \\
     & 100\,fps input (90\,ms)$^\dagger$ & 44.3 & 48.8 & 64.8 \\
     & 50\,fps input (180\,ms)$^\dagger$ & 47.3 & 49.6 & 67.4 \\
     & 25\,fps input (360\,ms)$^\dagger$ & 36.6 & 41.6 & 68.8 \\
    \addlinespace[2pt]
     & Action expert at 50\,Hz & 63.9 & 65.7 & 70.0 \\
     & Action expert at 25\,Hz & 45.2 & 41.4 & 55.7 \\
    \addlinespace[2pt]
     & $-$LSTM (motion feature) & 11.4 & 13.9 & 64.3 \\
     & LSTM w/o auxiliary loss & 17.4 & 19.3 & 61.0 \\
     & LSTM $\to$ optical flow & 33.1 & 37.3 & 65.3 \\
     & SmolVLA (same training) & 13.1 & 11.5 & 50.7 \\
    \bottomrule
  \end{tabular*}
\end{table}

\textbf{Motion estimation (H1).}
Removing the LSTM (the token $m$ and its auxiliary loss) cuts success on moving objects to the level of SmolVLA trained the same way, while static success barely changes (Table~\ref{tab:ablation}).
When the object passes without the LSTM, the gripper starts closing a median 4.5\,cm behind it, whereas PEACH does not lag ($-0.1$\,cm); the lag already appears at 0.3\,m/s (2.4\,cm), far beyond the 0.4\,cm that Eq.~\eqref{eq:error_naive} predicts at the 14\,ms action age, so it is a tracking lag: the policy follows the object's position but not its speed.
This variant still receives fresh keypoints that bypass the VLM at the same 14\,ms action age, so a supervised motion feature is needed (H1).
Without its auxiliary loss and pretraining, the LSTM reaches only 21.5\% and 27.9\% on moving seen objects, so temporal input alone does not suffice.
Replacing the LSTM with frozen RAFT-S optical flow~\cite{teed2020raft} and a small CNN, with the same auxiliary loss and at 100\,Hz, lowers success on moving seen objects to 48.0\% and 49.6\%, so the motion encoder also matters.

\textbf{Generalization.}
On 22 unseen objects, PEACH drops by 30--31 points (static: 22) but keeps over four times the moving-object success of SmolVLA trained the same way.

\textbf{Frame rate (H2).}
With the encoder and the LSTM retrained at 25--250\,fps (Table~\ref{tab:ablation}), success saturates at 250\,fps, where the object moves at most 7.2\,mm between frames (18\,mm at 100\,fps); a faster action expert or motion blur in real images might favor 500\,fps.
Below 250\,fps, static success is unchanged, but under acceleration, 50--100\,fps lose 15--17 points relative to 500\,fps and 25\,fps loses 30.
There, all rates reach 87--92\% at 0.1\,m/s, but from 0.5\,m/s on, 50--100\,fps stay 10--27 points below 500\,fps.
The loss is larger on objects speeding up at grasp: at 25--100\,fps, success on them is on average 15--24 points below that on objects slowing down, against a gap of 6 points at 250--500\,fps.
With a 180\,ms window, as wide as at 50\,fps, 500\,fps shows a similar 17-point gap (36\,ms window: 5) but still beats 50\,fps (84.0\% vs.\ 75.5\% and 83.1\% vs.\ 73.9\%), so both a short window and fresh frames seem to help.
Slowing the action expert from 100\,Hz to 50 and 25\,Hz also widens this gap between objects speeding up and slowing down, from 6 to 18 and 25 points.

\section{Experimental Plan}
\label{sec:plan}

\textbf{Testing H1.}
We will train PEACH and the variants without the LSTM or its auxiliary loss with random fast-pathway delays and test them at action ages of 14--140\,ms at constant and changing speeds; H1 predicts that PEACH's gripper-to-object errors at closure onset stay small as age grows; errors that grow as they do without the LSTM would refute it.

\textbf{Testing H2.}
We will add 50\,fps with a 25\,Hz action expert, completing a $2\times2$ design with 500\,fps and 100\,Hz, to test whether the two rates interact; H2 predicts that the gain from either rate grows with belt speed and acceleration; a gain that is flat across speeds and accelerations would refute it.

\textbf{Real-robot validation.}
We will deploy PEACH on a real arm with a conveyor reaching 1.89\,m/s and two high-speed cameras, after retraining it in simulation on a model of that arm.
Running all components concurrently on two RTX~5080s with CUDA graphs and stream priorities keeps every median latency and the mean action age (13\,ms) within the simulated values; on the robot, we will measure real camera delays, report success at constant and changing belt speeds, and compare PEACH with a 50\,fps variant to test H2.
Auxiliary labels will come from the belt encoder and classical tracking methods; the action expert will be fine-tuned on real demonstrations.
We will also complete three seeds for the action-expert variants.

\section{Limitations}
The main open question is the sim-to-real gap: real cameras add delays our latencies exclude, and the auxiliary labels rely on simulator ground truth.
PEACH also loses about 30 points on unseen moving objects and might need more diverse training objects to generalize.
Finally, the setting is narrow, with one object and instruction on a straight belt; language-based target selection and curved motion remain open.

\section{Conclusion}
\label{sec:conclusion}
We modeled a latency-induced error for fast, accelerating objects and proposed PEACH, which feeds a motion feature from high-speed vision to an asynchronous action expert.
In simulation at up to 1.8\,m/s and 2.5\,m/s$^2$, PEACH outperforms eight VLA and WAM baselines by at least 70 points on moving objects, and ablations are consistent with H1 and H2; we will next validate PEACH with a real robot arm and conveyor.
VLAs and WAMs have markedly improved success on long-horizon and zero-shot tasks in static environments, but dynamic objects remain a gap.
Adapting to them is essential for robots to attain human-like physical abilities, yet it remains difficult.
We hope this work is a step toward robot foundation models that handle fast-moving objects.

\section*{AI Use Statement}
We used Claude (Anthropic) to polish the text, create the figures, and help write code. All claims and interpretations are original to the authors, who take full responsibility.

\renewcommand{\bibfont}{\footnotesize}

\end{document}